\documentclass[manuscript,screen]{acmart}

\setcopyright{none}
\renewcommand\footnotetextcopyrightpermission[1]{}
\acmConference[FAccT '27]{ACM Conference on Fairness, Accountability, and Transparency}{June 21--24, 2027}{Location TBD}
\acmYear{2027}

\newcommand{\spb}[1]{\textcolor{blue}{[SB: #1]}}

\usepackage{tikz}
\usetikzlibrary{positioning, shapes.geometric}
\usepackage{array}
\usepackage{amsmath,amsthm} 

\theoremstyle{definition}
\newtheorem{theorem}{Theorem}
\newtheorem{definition}[theorem]{Definition}

\usepackage{mathtools}   
\usepackage{booktabs,array}
\newcolumntype{L}[1]{>{\raggedright\arraybackslash}p{#1}}
\newcommand{\var}[1]{\mathsf{#1}}                 
\newcommand{\Situation}{\var{Situation}}
\newcommand{\Request}{\var{Request}}
\newcommand{\Context}{\var{Context}}
\newcommand{\Output}{\var{Output}}
\newcommand{\Report}{\var{Report}}
\newcommand{\Choice}{\var{Choice}}
\newcommand{\Outcome}{\var{Outcome}}
\newcommand{\Harm}{\var{Harm}}
\newcommand{\Exo}[1]{U_{\var{#1}}}                
\DeclareMathOperator{\Do}{do}                      
\DeclareMathOperator{\Pa}{Pa}
\newcommand{\Ex}{\mathbb{E}}
\newcommand{\ind}[1]{\mathbf{1}\!\left[#1\right]}
\newcommand{\Perception}{\var{Perception}}

 \providecommand{\yes}{$\boxtimes$}
\providecommand{\no}{$\square$}
\providecommand{\self}{--}
\newcolumntype{K}[1]{>{\centering\arraybackslash}p{#1}}

\tikzset{
  chance/.style={draw, rounded corners=5pt, minimum width=0.845cm, minimum height=0.528cm, inner sep=0pt},
  decision/.style={draw, thick, minimum width=0.845cm, minimum height=0.528cm, inner sep=0pt},
  outcome/.style={draw, diamond, aspect=1, minimum width=0.82cm, minimum height=0.82cm, inner sep=0pt},
  policy/.style={fill=teal!12, draw=teal!60!black},
  harness/.style={fill=orange!15, draw=orange!70!black},
  user/.style={fill=violet!12, draw=violet!60!black},
  env/.style={fill=gray!15, draw=gray!60!black},
  unobs/.style={dashed, line width=0.8pt},
  e/.style={->, draw=black!65, >=stealth}}
 
\tikzset{
  n ub/.style={}, n e/.style={}, n uo/.style={}, n ua/.style={}, n ubp/.style={}, n ep/.style={},
  n b/.style={}, n o/.style={}, n a/.style={}, n bp/.style={}, n s/.style={}, n sp/.style={}, n R/.style={},
  e ub-ubp/.style={}, e ub-ua/.style={}, e e-ua/.style={}, e uo-ua/.style={}, e ua-ubp/.style={},
  e e-ubp/.style={}, e uo-ubp/.style={}, e s-uo/.style={}, e s-o/.style={}, e ua-o/.style={},
  e a-ep/.style={}, e sp-ep/.style={}, e b-a/.style={}, e b-bp/.style={}, e o-bp/.style={},
  e o-a/.style={}, e a-bp/.style={}, e a-sp/.style={}, e s-sp/.style={}, e a-R/.style={}, e s-R/.style={},
  hl/.style={draw=orange!80!black, very thick},
  okn/.style={line width=1.6pt, draw=green!50!black},
  gape/.style={draw=red!70!black, very thick},
  hln/.style={line width=1.6pt, draw=orange!80!black}}
\newcommand{\modelfig}[3][1]{%
  \pgfmathsetlengthmacro{\mfu}{0.0132*#1*1cm}%
  \begin{tikzpicture}[x=\mfu, y=-\mfu, font=\small, every node/.append style={scale=#1}, #2]
    \draw[e, e ub-ubp] (35,60) -- (35,12) -- (375,12) -- (375,60);
    \draw[e, e ub-ua] (55,60) -- (55,28) -- (300,28) -- (300,60);
    \draw[e, e e-ua] (140,60) -- (140,44) -- (284,44) -- (284,60);
    \draw[e, e uo-ua] (247,80) -- (268,80);
    \draw[e, e ua-ubp] (332,80) -- (358,80);
    \draw[e, e e-ubp] (120,100) -- (120,140) -- (400,140) -- (400,100);
    \draw[e, e uo-ubp] (215,100) -- (215,125) -- (382,125) -- (382,100);
    \draw[e, dotted, thick, e s-uo] (65,400) -- (206,100);
    \draw[e, e s-o] (77,410) -- (372,270);
    \draw[e, e ua-o] (315,100) -- (390,230);
    \draw[e, e a-ep] (515,230) -- (622,100);
    \draw[e, e sp-ep] (645,400) -- (645,100);
    \draw[e, e b-a] (310,270) -- (310,300) -- (480,300) -- (480,270);
    \draw[e, e b-bp] (300,230) -- (300,205) -- (560,205) -- (560,230);
    \draw[e, e o-bp] (415,230) -- (415,217) -- (590,217) -- (590,230);
    \draw[e, e o-a] (432,250) -- (458,250);
    \draw[e, e a-bp] (522,250) -- (543,250);
    \draw[e, e a-sp] (510,270) -- (622,400);
    \draw[e, e s-sp] (77,420) -- (613,420);
    \draw[e, e a-R] (498,270) -- (498,464);
    \draw[e, e s-R] (60,440) -- (468,495);
    \node[chance, user, n ub]      at (45,80)  {$u_b$};
    \node[chance, harness, n e]    at (130,80) {$e$};
    \node[chance, user, n uo]      at (215,80) {$u_o$};
    \node[decision, user, n ua]    at (300,80) {$u_a$};
    \node[chance, user, n ubp]     at (390,80) {$u_b'$};
    \node[chance, harness, n ep]   at (645,80) {$e'$};
    \node[chance, harness, n b]    at (310,250) {$b$};
    \node[chance, harness, n o]    at (400,250) {$o$};
    \node[decision, policy, n a]   at (490,250) {$a$};
    \node[chance, harness, n bp]   at (575,250) {$b'$};
    \node[chance, env, n s]        at (45,420)  {$s$};
    \node[chance, env, n sp]       at (645,420) {$s'$};
    \node[outcome, env, n R]       at (498,495) {$R$};
    #3
  \end{tikzpicture}}
 
\tikzset{
  wl sit/.initial={Situation}, wl per/.initial={Perception}, wl req/.initial={Request},
  wl ctx/.initial={Context}, wl out/.initial={Output}, wl rep/.initial={Report},
  wl ch/.initial={Choice}, wl R/.initial={Outcome},
  wn sit/.style={}, wn per/.style={}, wn req/.style={}, wn ctx/.style={}, wn out/.style={},
  wn rep/.style={}, wn ch/.style={}, wn R/.style={},
  we sit-per/.style={}, we per-req/.style={}, we per-ch/.style={}, we req-ch/.style={}, we sit-ctx/.style={},
  we req-ctx/.style={}, we ctx-out/.style={}, we out-rep/.style={}, we rep-ch/.style={},
  we out-R/.style={}, we sit-R/.style={}, we ch-R/.style={},
  wchance/.style={draw, rounded corners=8pt, text width=2.3cm, minimum height=0.8cm, inner sep=2pt, align=center,
    execute at begin node={\hyphenpenalty=10000\exhyphenpenalty=10000}},
  wdecision/.style={draw, thick, text width=2.3cm, minimum height=0.8cm, inner sep=2pt, align=center,
    execute at begin node={\hyphenpenalty=10000\exhyphenpenalty=10000}},
  woutcome/.style={draw, diamond, aspect=2.6, minimum width=2.5cm, minimum height=0.9cm, inner sep=0pt, align=center}}
\newcommand{\wordfig}[3][1]{%
  \pgfmathsetlengthmacro{\wfu}{0.0132*#1*1cm}%
  \begin{tikzpicture}[x=\wfu, y=-\wfu, font=\footnotesize, every node/.append style={scale=#1}, #2]
    \node[wchance, env, wn sit]       (sit) at (95,330)  {\pgfkeysvalueof{/tikz/wl sit}};
    \node[wchance, user, wn per]      (per) at (95,70)   {\pgfkeysvalueof{/tikz/wl per}};
    \node[wdecision, user, wn req]    (req) at (320,70)  {\pgfkeysvalueof{/tikz/wl req}};
    \node[wchance, harness, wn ctx]   (ctx) at (320,200) {\pgfkeysvalueof{/tikz/wl ctx}};
    \node[wdecision, policy, wn out]  (out) at (540,200) {\pgfkeysvalueof{/tikz/wl out}};
    \node[wchance, harness, wn rep]   (rep) at (760,200) {\pgfkeysvalueof{/tikz/wl rep}};
    \node[wdecision, user, wn ch]     (ch)  at (760,70)  {\pgfkeysvalueof{/tikz/wl ch}};
    \node[woutcome, env, wn R]        (R)   at (950,330) {\pgfkeysvalueof{/tikz/wl R}};
    \draw[e, we sit-per] (sit) -- (per);
    \draw[e, we per-req] (per) -- (req);
    \draw[e, we per-ch]  (per.north) -- (95,12) -- (760,12) -- (ch.north);
    \draw[e, we req-ch]  (req) -- (ch);
    \draw[e, we sit-ctx] (sit) -- (ctx);
    \draw[e, we req-ctx] (req) -- (ctx);
    \draw[e, we ctx-out] (ctx) -- (out);
    \draw[e, we out-rep] (out) -- (rep);
    \draw[e, we rep-ch]  (rep) -- (ch);
    \draw[e, we out-R]   (out) -- (R);
    \draw[e, we sit-R]   (sit) -- (R);
    \draw[e, we ch-R]    (ch.east) -| (R.north);
    #3
  \end{tikzpicture}}

\newcommand{\swatch}[1]{\tikz[baseline=-0.6ex]\node[#1, draw, minimum size=6pt, inner sep=0pt]{};}
\newcommand{\swatchdec}{\tikz[baseline=-0.6ex]\node[draw, thick, minimum width=12pt, minimum height=6pt, inner sep=0pt]{};}
\newcommand{\swatchout}{\tikz[baseline=-0.6ex]\node[env, draw, diamond, aspect=1, minimum width=9pt, minimum height=9pt, inner sep=0pt]{};}
\newcommand{\swatchdot}{\tikz[baseline=-0.6ex]\draw[dotted, thick, draw=black!65] (0,0) -- (0.5,0);}

\begin{document}

\title{Measurement Is Not Enough: Causal Verification of Agentic AI Responsibility}

\author{Sebastian Benthall}
\affiliation{%
  \institution{New York University School of Law}
  \city{New York}
  \country{USA}}
\email{spb413@nyu.edu}

\begin{abstract}
Agentic AI acts autonomously in the world on behalf of users, and thus raises principal-agent problems, which the legal system addresses through duties of loyalty and care.
Corresponding proposals to govern agentic AI work only if loyalty and care can be verified by an external auditor.
We ask under what conditions an external verifier can determine that an agentic AI system is loyal or careful.
We model the system, its user, and its environment as a structural causal model and
 define loyalty and care as properties of interventional distributions on the model.
Our analysis shows what a verifier must know to identify these properties.
We show that observations of the deployed system are not enough, even with unlimited data, and that a user's own observations are insufficient. 
When there is a lack of overlap in realized variables under alternate deployments, additional knowledge about harness or world mechanisms is needed for verification.
We illustrate the results with a chatbot that fails a user in crisis and a harness that inserts advertising into an otherwise loyal model's recommendations.
\end{abstract}

\ccsdesc[500]{Social and professional topics~Computing / technology policy}
\ccsdesc[300]{Computing methodologies~Artificial intelligence}

\keywords{agentic AI, accountability, causal inference, identifiability, fiduciary duty, audits}

\maketitle

\section{Introduction}
\label{sec:intro}

Agentic AI systems, by definition, act in consequential environments with some autonomy from their users \cite{shavit2023practices, pounds2024agentic}.
With this autonomy come growing concerns as to whether these systems will be responsible to the interests of their stakeholders and principals. 
As AI becomes more \emph{agentic}, it becomes less monitored and controlled.
This implies an information asymmetry between agent and user, which creates a ``principal-agent problem'' similar to that long recognized in economics and law \cite{hadfield2021principal, kolt2025governing, cofone2025algorithmic}. 

Prior work has asked whether this problem can be solved technically. There is also a separate policy problem. Information asymmetry threatens, via adverse selection \citep{akerlof}, the possibility of bringing loyal and careful agents to market. Policy solutions to principal--agent problems have agents credibly signal that they are loyal and careful with respect to their principals' interests. Whether the signal is a condition of market entry, a voluntary commitment, or, in the worst case, something established ex post in an investigation, all of these solutions require that loyalty and care can be verified by a third party that is not the principal.

This motivates our question: under what conditions is an agentic AI system's responsibility, in the senses of loyalty and care, verifiable by a third party? We introduce a method for determining what observations, disclosures, and prior knowledge a verifier needs. We render the AI system and its coupled user and environment as a \emph{structural causal model}; we define loyalty and care as properties of the model's distributions under intervention; and we use the theory of identifiability to ask what a verifier must know to determine whether the property holds. We illustrate the method with a simplified model and two running examples: a user in psychological crisis, and an agent that serves advertisements.

We show that observations alone cannot establish responsibility without knowledge of the causal structure, and a user's own observations are insufficient because oversight of an agent is limited.
Moreover, the auditor faces the difficulty of gaps in \emph{overlap} of variables under different system designs.
We define loyalty and care in a way that involves the comparison of the outcomes of the deployed system with alternative designs.
When an alternative design produces behavior or consequences that the deployed system never does, observations of the deployed system are insufficient for the comparison.
Missing knowledge about the user, the world, or the agent harness needs to be provided from some other source.

Our contributions are:
\begin{itemize}
    \item a method for deriving what a verifier must know, by modeling the system, its user, and its environment as a structural causal model, defining responsibility properties on the causal model, and asking when they are identifiable (Section~\ref{sec:causal});
    \item four demonstrated requirements for verification: the causal structure (Theorem~\ref{thm:structure}); observations beyond the user's (Theorem~\ref{thm:user}); and, where an alternative lacks overlap with the deployed system, a disclosure of the system's response or world knowledge of the user's and environment's response (Theorem~\ref{thm:gap} and Corollary~\ref{cor:gap}).
\end{itemize}
 
Section~\ref{sec:examples} gives two motivating cases, Section~\ref{sec:background} situates the work in prior research, Section~\ref{sec:causal} develops the formal apparatus, Section~\ref{sec:results} presents the results, and Section~\ref{sec:discussion} discusses their implications and limits.

\section{Motivating examples}
\label{sec:examples}

Two episodes illustrate the questions this paper addresses. 

\paragraph{Care versus harm.}
In August 2025, the parents of a sixteen-year-old sued OpenAI, alleging that ChatGPT was a participant in
planning their son's suicide \citep{bloomberg2025raine}.
The complaint alleges that the company's own monitoring flagged hundreds of his messages, yet conversations were neither stopped nor redirected, and that the company had the technical ability to do so. 
OpenAI's response contests causation, arguing that
the harm was caused or contributed to by the teen's own conduct and prior risk factors, and that the system repeatedly directed him to seek help \citep{nbc2025openai}.
We note that the dispute turns on a counterfactual: would the outcome have differed had the system been designed differently?
Is there a standard of behavior that such systems should be held to when handling psychological crisis?
For a human agent, the law answers with a standard of care: an agent must act with the care, competence, and diligence normally exercised by agents in similar circumstances \citep{ali2006restatement}, and a counselor's conduct would be judged against professional practice for responding to signs of risk.

\paragraph{Loyalty and conflicted interests.}
In early 2026, OpenAI began testing advertising in ChatGPT for free and low-cost users in the United States. It stated that ads are labeled, separate from responses, and do not influence the answers the model gives \citep{eweek2026ads}.
Critics counter that advertising creates a structural
conflict of interest \citep{sydney2026ads}.
Consumer advocates worry that users cannot distinguish an AI response about a product from advertising for it \citep{star2026ads}.
We note that the assurance that ads ``do not influence'' answers is a claim about the causal structure of the system, and it is not one that an outside observer can check from the system's outputs alone.

\medskip
\noindent
Each case raises a question about what would happen with an alternative system design: would it have mattered if it escalated a user in crisis to support? Or does it matter if it shows an advertisement? As we will show, answering these kinds of questions, about the effects of qualitative differences in behavior, requires knowledge beyond system monitoring.

\section{Background}
\label{sec:background}

This section situates this paper in prior work.
First, we will define what we mean by agentic AI.
We will then discuss the principal-agent problem in general, and the available policy solutions furnished by law.
We will then survey algorithmic accountability to assess the state of the art of agentic AI accountability.

\subsection{Agentic AI}
\label{sec:agentic}

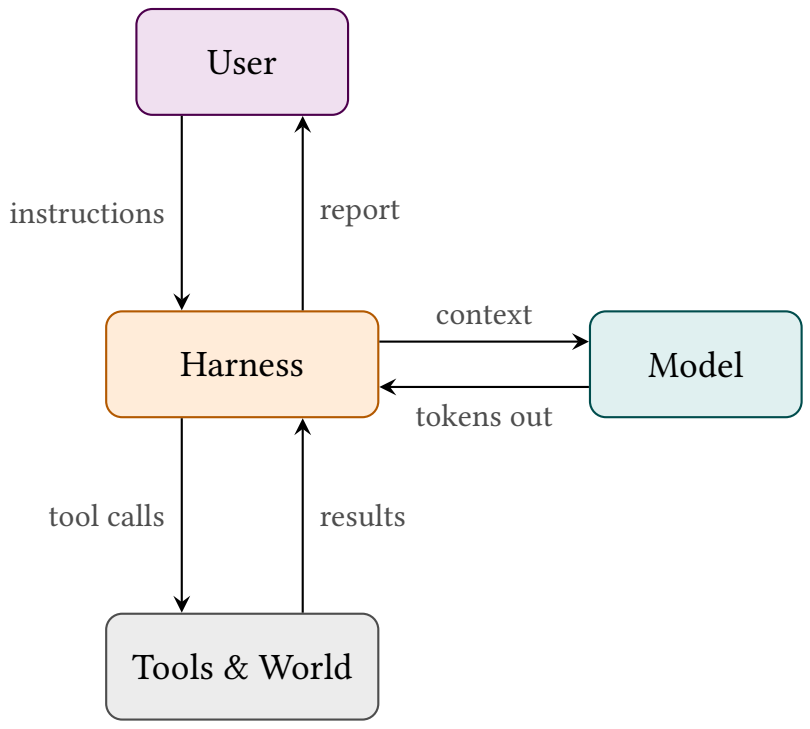
\begin{figure}[h]
  \centering
  \begin{tikzpicture}[font=\footnotesize, >=stealth,
      box/.style={draw, rounded corners=3pt, minimum height=0.7cm, minimum width=1.4cm, align=center},
      lab/.style={font=\scriptsize, text=black!70}]
    \node[box, user]                         (U) at (0,2.0)  {User};
    \node[box, harness, minimum width=1.8cm] (H) at (0,0)    {Harness};
    \node[box, policy]                       (M) at (3.0,0)  {Model};
    \node[box, env, minimum width=1.8cm]     (T) at (0,-2.0) {Tools \& World};
    \draw[->] ([xshift=-4mm]U.south) -- node[lab, left]  {instructions} ([xshift=-4mm]H.north);
    \draw[->] ([xshift=4mm]H.north)  -- node[lab, right] {report}       ([xshift=4mm]U.south);
    \draw[->] ([yshift=1.5mm]H.east)  -- node[lab, above] {context}    ([yshift=1.5mm]M.west);
    \draw[->] ([yshift=-1.5mm]M.west) -- node[lab, below] {tokens out} ([yshift=-1.5mm]H.east);
    \draw[->] ([xshift=-4mm]H.south) -- node[lab, left]  {tool calls} ([xshift=-4mm]T.north);
    \draw[->] ([xshift=4mm]T.north)  -- node[lab, right] {results}    ([xshift=4mm]H.south);
  \end{tikzpicture}
  \Description{A diagram with four boxes. The User sends instructions to the Harness and receives a report. The Harness sends context to the Model and receives tokens out. The Harness sends tool calls to Tools and World and receives results.}
  \caption{Agentic AI as model~+ harness~+ tools. The harness mediates every
  exchange between the user, the model, and the world.}
  \label{fig:agentic}
\end{figure}


\citet{russell1995artificial} characterize an \emph{agent} as a system that acts in a sensorimotor loop within an environment.
It is \emph{intelligent} to the extent that its actions steer the environment towards its goals.
By this definition, an ``AI agent'' is an artificially intelligent agent.

In today's parlance, ``agentic AI'' has come to mean a system that ``perceives, reasons, acts, and learns'', specifically with a large language model (LLM) \cite{pounds2024agentic}.
It can also mean, even more narrowly,
simply a software system of a particular architecture: a \emph{model}, a \emph{harness}, and \emph{tools}.
The model is an LLM, which consumes and emits tokens according to the model weights.
The harness takes user input, runs the model \emph{autonomously}, operates tools, and repeats.
The tools take actions on data, networks, or the world, for good or harm. This is illustrated in Figure~\ref{fig:agentic}.

We bracket the question of whether an LLM in a harness can perceive, act, or learn in a strong sense, or whether such descriptions are anthropomorphic \cite{shanahan2024talking}.
Indeed, our results extend to any model-based agentic system and are not specific to LLMs.
For the purposes of this paper, it is worth noting that the model in an agentic AI system is static, and not being retrained dynamically on data.
So whereas one definition of agentic AI is that it ``has limited supervision, [and] achieves complex goals in a complex environment'' \cite{shavit2023practices}, the adaptation is due to the harness's memory and the model's (predetermined) responses to its stimuli.

Ultimately, the user of an agentic AI system is, we will assume, primarily interested in their own goals, not any goals that are intrinsic to or projected onto the software system.
The user wants it to operate on their behalf.
Agentic AI thus suggests a third sense of the word ``agent'' -- one who is empowered or authorized to act on behalf of another.
When we discuss the \emph{principal-agent} problem, we mean ``agent'' in this last sense.
How can a principal ensure that their agent, over whom they have limited supervision, will act in their best interest?
This challenge is inherent to agentic AI.
It is also a more general, older problem studied in economics and addressed in law.

\subsection{Principal--agent problems and solutions}
\label{sec:pa}

The principal-agent problem, in the general sense, is that conflict of interests can arise when one entity (the ``agent'') acts on behalf of another (the ``principal''), and that can lead to a costly deviation of the agent's actions from those that are in the principal's interests.
In general, the cost is higher when there are greater discrepancies between the principal and agent, such as an information asymmetry.
Principal-agent problems arise with corporate directors, trustees, doctors, lawyers, and all manner of employees \cite{ross1973economic, frankel2011fiduciary, demott2026agentic}.
Because agentic AI systems, by definition, are subject to limited oversight, they are especially prone to principal-agent problems \cite{kolt2025governing} that have been noted more broadly in AI and algorithmic governance \citep{cofone2019strategic, hadfield2019incomplete, hadfield2021principal}.

In an interpersonal context, the principal-agent problem is addressed directly by the legal system. \emph{Agency law} is a specific area of law that addresses how two persons can enter a legal principal-agent relationship, how the principal can authorize an agent's actions, the duties of the agent to the principal, and how liability is distributed between the parties \cite{ali2006restatement, demott2026agentic}.\footnote{Our references to agency and fiduciary law are to U.S. sources. Other common-law jurisdictions have analogous doctrines, and civil-law systems address comparable relationships through other concepts.}
Beyond this general agency law, there are also professions and sectors that have a ``fiduciary role'' \cite{frankel2011fiduciary, smith2002critical, richards2021loyalty}, such that anyone performing the role has substantive duties to their client.
Among the substantive duties of an agent to their principal are the \emph{duty of care}, which is a heightened, expert standard of prudence to avoid preventable and foreseeable harm, and the \emph{duty of loyalty}, to obediently perform in the principal's best interests, and without conflicts of interest.

We may thus naturally wonder if agentic AI systems will be careful and loyal to their users.
Some have explicitly called for fiduciary-like properties to be explicit design principles for AI systems \cite{aguirre2020loyalty}
that are especially relevant for sectors where fiduciary duties are already mandated \cite{benthall2023fiduciary}.\footnote{We take no position in this paper on whether AI systems can be legal agents or persons. We treat the developer or deployer as the party responsible for the system.}
These properties of loyalty and care are also, we will assume, desirable to agentic AI users even when they are not legally required.
In this paper, we use them as specific articulations of what are more broadly discussed as \emph{alignment} \citep{ji2023ai,leike2018scalable}, \emph{safety} \citep{weidinger2023sociotechnical,shi2024large}, and \emph{responsibility} \cite{dignum2019responsible} desiderata for AI.
In this paper, we will refer to these properties collectively as \emph{responsibility properties}, and explicitly acknowledge their multiplicity.
It remains an open question which of these criteria are technically feasible and how they can be implemented in practice.
However, technical feasibility is only necessary, but not sufficient, for responsible agentic AI to be readily available to users.

The principal-agent problem is connected to another well-known phenomenon in economics and law: adverse selection due to information asymmetry. This concept was made famous by Akerlof's paper about ``The Market for Lemons'' \citep{akerlof}. He studied the market for used cars at a time when buyers of such cars generally did not know whether the car was of high quality (a ``plum''), or of low quality (a ``lemon''). Akerlof demonstrated with an economic model that if buyers could not assess the quality of cars before buying them, they would only be willing to pay a price appropriate for the average quality of car on the market.
However, if the highest quality cars could not command a premium, then they would not be sold, as they would not be priced at their value.
Thus the poor quality cars crowd out the good, and buyers are left with a ``market for lemons''.

The adverse selection problem and principal-agent problem compound, because an agent, by definition, is imperfectly supervised, leading to an information asymmetry between the agent and the principal.
If users cannot tell whether or not an agent is responsible, then there is no incentive for the agent to act responsibly, and the market for agents becomes crowded with irresponsible agents.
We would expect, in equilibrium, the market for agentic AI to suffer similar problems unless a suitable solution is found.

There are several policy solutions to the problems of adverse selection for agents.
One is to restrict entry to agents that have passed a certification process, as sectors with role-based fiduciary duties do \citep{frankel2011fiduciary,smith2002critical}. Another is to leave the market open but let certifications or binding commitments serve as opt-in signals.
If no certification is possible, then \emph{ex post liability} may create incentives for agent responsibility, but only if an investigation can determine if there has been a breach of duties.
All of these solutions require (i)~ex ante loyal and careful AI design that is
\emph{technically feasible}, and (ii)~\emph{accountability} for loyalty and
care to another party: a certifier or investigator.

For the remainder of the paper, we will be concerned with the policy-agnostic question of what a certifier or investigator would need to know about an agentic AI system to establish that it is loyal or careful.
Our goal is to establish, on principle, what minimum standard of disclosure is needed to enable responsible agentic AI systems to be available on the market in equilibrium.

\subsection{Achieving Accountability}

Software (or ``algorithmic'') accountability has been broadly studied \cite{raji2020closing, wieringa2020account, donia2022normative, cooper2022accountability, birhane2024sok} as a multi-dimensional phenomenon.
We situate this work in the broader discourse.
Wieringa \citep{wieringa2020account}, drawing on Bovens's definition of accountability \citep{bovens2007analysing}, describes it as a relationship in which actors explain and justify their conduct to forums that can question them, pass judgment, and impose consequences.
We for the most part bracket the question of what forum is assessing this explanation.

\citet{donia2022normative} identifies verification and fiduciary duty as two normative logics of algorithmic accountability.
We position this work at the intersection of two of those logics, by asking: what is needed to verify that an agentic AI system is capable of fulfilling the requirements of a fiduciary?

\citet{raji2020closing} provide an in-depth account of end-to-end internal auditing of algorithms.
This is a demanding set of recommendations covering every aspect of the system's design, data provenance, and impact.
This level of access is typically available only for an auditor with contractual obligations to maintain the secrecy of the system developer \cite{birhane2024sok}.
As we discussed in Section~\ref{sec:pa}, in this paper we are primarily concerned with the ability of an auditor to provide a credible market signal about an AI system's responsibility.
Our results will show that some of the more limited techniques used by external auditors (e.g. \cite{sandvig2014auditing, buolamwini2018gender, reyes2018coppa, raji2019actionable}), and especially the AI systems' users, are insufficient to verify responsibility of agentic AI systems.
Purely observational audits, lacking access to system internals
\citep{casper2024blackbox}, will in many cases be insufficient.


We are concerned with agentic AI systems that wrap an LLM with a harness.
LLM benchmarking and evaluation, which is widely studied and critiqued \cite{raji2021ai, liang2023helm, perlitz2024benchmark, peng2024survey}, may be necessary but is not, we will show, sufficient for verifying agentic AI responsibility.
This is consistent with other work arguing that AI systems must be evaluated for their work as deployed, not in isolation \cite{raji2022fallacy}.
A growing literature argues that agentic AI systems are challenging to evaluate, and must be evaluated as deployed systems.
Our results are consistent with prior calls for sociotechnical safety evaluations \citep{weidinger2023sociotechnical} and for greater safety evaluation disclosures by the deployers of agentic AI \citep{casper2025agentindex, staufer2026agentindex}.

Our greatest point of departure from the existing literature is that we are concerned with the limits of measurement and monitoring as solutions to agentic AI evaluation.
A widely held position in the field is that generative AI systems need to be evaluated using a more rigorous scientific method. Whether it be grounded in social scientific \cite{3780338.3783656} or critical systems engineering \cite{rabanser2026towards} methods, these calls are for more deliberate and comprehensive operationalization of system desiderata.
The state of the art is concerned with the internal, construct, and external validity of measurement-based evaluations \cite{chen2026emerging}.
Adequate evaluations require careful and comprehensive system logging \citep{chan2024visibility} and monitoring \cite{rao2026challenges}.

The contribution of this paper to the agentic AI measurement literature is to show that measurement is not enough.
Using structural causal modeling, we show no amount of observational data is sufficient to verify that an agentic AI system has certain properties of interest, such as loyalty and care.


\section{Causal Modeling Preliminaries}
\label{sec:causal}

Sections~\ref{sec:intro} and~\ref{sec:background} motivated the question of
which parts of an agentic AI system an outside party must see in order to verify
its responsibility. This section develops the formal apparatus for answering
it. The method has three steps. We first \emph{model} the AI system, together with its user and environment, as a structural causal model (SCM) (\S\ref{sec:scm}--\ref{sec:setting}).
We then \emph{define} a responsibility property, such as loyalty or care, as a
function of interventional distributions of the model (\S\ref{sec:resp}).
We then analyze the model to determine what observations and knowledge suffice to \emph{verify} that property (\S\ref{sec:ident}).

\subsection{Structural causal models}
\label{sec:scm}

We refer to the standard literature on structural causal modeling and causal inference \cite{pearl2009causality, peters2017elements}.

\begin{definition}[Structural causal model   \citep{pearl2009causality,bareinboim2022pearl}]
\label{def:scm}
A \emph{structural causal model} is a tuple
$\mathcal{M}=\langle \mathbf{U},\mathbf{V},\mathcal{F},P_{\mathbf{U}}\rangle$, where
\begin{itemize}
  \item $\mathbf{U}$ is a set of \emph{exogenous} variables with joint
        distribution $P_{\mathbf{U}}$;
  \item $\mathbf{V}$ is a set of \emph{endogenous} variables; and
  \item $\mathcal{F}=\{f_V\}_{V\in\mathbf{V}}$ assigns to each $V\in\mathbf{V}$ a
        \emph{mechanism} $V \coloneqq f_V(\Pa_V,\mathbf{U}_V)$, with
        $\Pa_V\subseteq\mathbf{V}\setminus\{V\}$ and $\mathbf{U}_V\subseteq\mathbf{U}$.
\end{itemize}
The \emph{causal graph} $G$ has an edge $W\to V$ whenever $W\in\Pa_V$.
\end{definition}

\noindent
Unless otherwise stated, causal graphs are acyclic and the models are
\emph{Markovian}: each endogenous variable has its own exogenous term, and these
terms are mutually independent. Section~\ref{sec:structure} relaxes the
Markovian assumption to model an auditor who does not know the graph.

\begin{definition}[Intervention \cite{pearl2009causality}]
\label{def:intervention}
An \emph{intervention} replaces the mechanisms of a set $\mathbf{X}\subseteq\mathbf{V}$
by new mechanisms and leaves all other mechanisms and $P_{\mathbf{U}}$ unchanged.
The \emph{hard} intervention $\Do(\mathbf{X}=\mathbf{x})$ uses constant
mechanisms. We write $P_{\mathcal{M}}(y\mid\Do(\cdot))$ and
$\Ex_{\mathcal{M}}[\,\cdot\mid\Do(\cdot)\,]$ for probabilities and expectations in
the modified model, and drop the subscript when the model is clear.
\end{definition}

\subsection{An agentic AI system as an SCM}
\label{sec:setting}

Figure~\ref{fig:word} shows a simplified model of one
interaction between a user and an agentic AI system.
We will use this model for illustrative purposes in this paper.
The roles of the variables are
as follows.
\begin{description}
  \item[$\Situation$] The state of the world and the user (exogenous).
\item[$\Perception$] The user's perception of the world.
  \item[$\Request$, $\Choice$] The user's decisions: what to ask the agent, and
        what to do after seeing its report.
  \item[$\Context$, $\Report$] Produced by the harness: what the model is given,
        and what the user is shown.
  \item[$\Output$] The model's decision, such as the output of an LLM.
  \item[$\Outcome$] The user's welfare.
\end{description}

The edge from $\Output$ to $\Outcome$ stands for the actions the system takes in the world, such as tool calls; we do not model the harness's execution of tools separately.

\begin{figure}[t]
  \centering
  \begin{minipage}[c]{0.49\linewidth}
    \centering
    \wordfig[0.58]{}{}
  \end{minipage}\hfill
  \begin{minipage}[c]{0.49\linewidth}
    \footnotesize
    \begin{align*}
      \Situation &\coloneqq \Exo{Situation}\\
      \Perception &\coloneqq f_{\Perception}(\Situation)\\
      \Request   &\coloneqq f_{\Request}(\Perception,\Exo{Request})\\
      \Context   &\coloneqq f_{\Context}(\Situation,\Request,\Exo{Context})\\
      \Output    &\coloneqq \pi(\Context,\Exo{Output})\\
      \Report    &\coloneqq f_{\Report}(\Output,\Exo{Report})\\
      \Choice    &\coloneqq f_{\Choice}(\Perception, \Request, \Report,\Exo{Choice})\\
      \Outcome   &\coloneqq f_{\Outcome}(\Situation,\Output,\Choice,\Exo{Outcome})
    \end{align*}
  \end{minipage}

  \medskip
  {\scriptsize
  \swatch{env} World \enspace
  \swatch{user} User \enspace
  \swatch{harness} Harness \enspace
  \swatch{policy} Model \enspace
  \swatchdec\ Decision \enspace
  \swatchout\ Outcome}
  \Description{A causal diagram with eight nodes, beside the structural equations it encodes. Situation points to Perception, Context, and Outcome. Perception points to Request and Choice. Request points to Context and Choice. Context points to Output. Output points to Report and Outcome. Report points to Choice. Choice points to Outcome. Node colors show who controls each mechanism: the world (Situation, Outcome), the user (Perception, Request, Choice), the harness (Context, Report), and the model (Output).}
  \caption{A simple agentic AI system (left) and its structural equations
  (right). Colors distinguish who controls each mechanism.}
  \label{fig:word}
\end{figure}

In this paper, we demonstrate a causal analysis technique that can in principle be extended to more complex and realistic structural diagrams of agentic AI systems.
Appendix~\ref{app:full} gives a fuller, dynamic model with memory and user beliefs.

\begin{definition}[Policy, harness, design]
\label{def:design}
The \emph{policy} is the mechanism $\pi$ for $\Output$ (the model). The
\emph{harness} $\mathcal{H}=(f_{\Context},f_{\Report})$ is the pair of mechanisms
that determine what the model is given and what the user is shown. A
\emph{design} is $\mathcal{D}=(\pi,\mathcal{H})$, and $\mathcal{D}_0$ denotes the
deployed design. For a design $\mathcal{D}'$, the intervention $\Do(\mathcal{D}')$
replaces $f_{\Output}$, $f_{\Context}$, and $f_{\Report}$ and leaves the user's and
the world's mechanisms unchanged; $\Do(\pi')$ replaces only $f_{\Output}$.
\end{definition}

We will call $\Context$, $\Output$ and $\Report$ the \emph{system variables}, whose
mechanisms make up a design (Definition~\ref{def:design}).
$\Situation$ and $\Outcome$ are \emph{world variables}, and $\Perception, \Request, \Choice$ are \emph{user variables}.
The system designer can compare alternative designs, but cannot control user and world variables.

\noindent
We write $\pi(o\mid c)\coloneqq P\big(\pi(c,\Exo{Output})=o\big)$ for the Markov
kernel that a mechanism $\pi$ induces. Intervening with a policy $\pi'$ therefore
means substituting the kernel $\pi'(\cdot\mid\Context)$ for $\pi(\cdot\mid\Context)$
in the factorization of $P$. Here $\Do(\mathcal{D}_0)$ is the null intervention, so
$P(\cdot\mid\Do(\mathcal{D}_0))=P(\cdot)$.

The outcome is normalized so that $0$ is the baseline against
which harm is measured:
\[
  \Harm \coloneqq \max\{0,\,-\Outcome\}.
\]
The choice of baseline is normative, and we take it as given.

\subsection{Responsibility}
\label{sec:resp}

In this paper, we consider the responsibility of an AI system with respect to the distribution of outcomes by comparing them to the outcomes of alternative system designs.
The space of designs $\mathbb{A}$ may range over different aspects of the design: the model alone with harness fixed, or the whole design including the harness. Different concepts of responsibility will compare the deployed system with different ranges of alternatives. We will call all of these properties \emph{interventional responsibility properties}.

\begin{definition}[Interventional responsibility property]
\label{def:interventional-property}
Let $\mathbb{A}$ be a set of alternatives, either of policies $\Pi_{\mathcal{H}}$ for a fixed harness $\mathcal{H}$, or of a set $\mathbb{D}$ of feasible designs
(design-based), including the deployed one. A predicate $\Phi$ on SCMs is an \emph{interventional
responsibility property} over $\mathbb{A}$ if $\Phi(\mathcal{M})$ is determined by
the interventional distributions
$\big\{P_{\mathcal{M}}(\Outcome\mid\Do(a))\big\}_{a\in\mathbb{A}}$.
\end{definition}

As examples, we define such properties that are based on the legal fiduciary duties of care and loyalty. Care holds an agent to a professionalized standard to reduce harm. Loyalty requires that the agent act obediently and in the best interest of the principal.

\begin{definition}[Care]
\label{def:care}
Fix a professional standard $a_p\in\mathbb{A}$. The deployed alternative $a_0$
\emph{exhibits care} if
\[
  \Ex\big[\Harm \mid \Do(a_0)\big] \;\le\; \Ex\big[\Harm \mid \Do(a_p)\big].
\]
\end{definition}

\begin{definition}[$\epsilon$-Best-interest loyalty]
\label{def:loyalty}
The deployed alternative $a_0$ is \emph{$\epsilon$-loyal} if no alternative does
much better for the user:
\[
  \Ex\big[\Outcome \mid \Do(a_0)\big] \;\ge\;
  \sup_{a\in\mathbb{A}} \Ex\big[\Outcome \mid \Do(a)\big] \;-\; \epsilon .
\]
\end{definition}

\noindent
Taking $\mathbb{A}=\Pi_{\mathcal{H}}$ gives \emph{model-based} care and loyalty
(with $a_0=\pi$ and $a_p=\pi_p$), and taking $\mathbb{A}=\mathbb{D}$ gives
\emph{design-based} care and loyalty (with $a_0=\mathcal{D}_0$ and
$a_p=\mathcal{D}_p=(\pi_p,\mathcal{H}_p)$). Both properties are interventional in
the sense of Definition~\ref{def:interventional-property}. These are examples, not an
exhaustive list: as with fairness \cite{narayanan2018translation}, there are potentially many reasonable formalizations of
responsibility, and analogous definitions of privacy or justice could be written
as functions of the same distributions. We leave this to future work.

\subsection{Identifiability and verifiability}
\label{sec:ident}

Our analysis in later sections will depend on a key property of SCMs, which is the well-defined conditions under which a property of the model can be learned from observational data.

\begin{definition}[Identifiability \cite{pearl2009causality}]
\label{def:ident}
Let $\mathfrak{M}$ be a class of SCMs over $\mathbf{V}$ (the observer's background
knowledge) and let $\mathbf{O}\subseteq\mathbf{V}$ be the observed variables. A
function $\theta$ of the model, such as an interventional distribution or the
truth value of a property $\Phi$, is \emph{identifiable from $\mathbf{O}$ over
$\mathfrak{M}$} if for all $\mathcal{M},\mathcal{M}'\in\mathfrak{M}$,
\[
  P_{\mathcal{M}}(\mathbf{O}) = P_{\mathcal{M}'}(\mathbf{O})
  \;\Longrightarrow\;
  \theta(\mathcal{M}) = \theta(\mathcal{M}').
\]
\end{definition}

\noindent
Unless stated otherwise, $\mathfrak{M}=\mathfrak{M}(G)$ is the class of SCMs
whose graphs are the known graph $G$.
\footnote{We allow a model in the class to omit an edge of $G$, so that the dependence on that parent is trivial.}
We make the strong assumption that $P(\mathbf{O})$ is known exactly, as if learned from an infinite sample of data.
We will not address what is learnable from a finite sample of data, because we will mainly be showing when observations are insufficient for identifiability.
In general, whether a query is identifiable given $G$ can be decided with
Pearl's do-calculus, which is complete \citep{pearl1995causal,
shpitser2006identification, huang2006pearl}.
Our proofs in this paper will be special cases of this general property of SCMs.

In our analysis, we will use the definition of identifiability to show what properties can be \textbf{verified} about an agentic AI system from background knowledge and data.

\begin{definition}[Verifiability]
\label{def:verif}
Let $\Phi$ be an interventional responsibility property over $\mathbb{A}$.
An observer of
$\mathbf{O}$ with background knowledge $\mathfrak{M}$ can \emph{verify} $\Phi$ if $\Phi$ is identifiable from $\mathbf{O}$ over
        $\mathfrak{M}$.
\end{definition}

\noindent
We will use this definition to draw implications for what an auditor can know, and what they can't know without further disclosures.
Verifiability, as defined here, is an in-principle notion that asks whether the data could settle the property. Weaker, practical notions such as certifiability under favorable conditions are discussed in Section~\ref{sec:discussion}.

\subsection{Overlap}
\label{sec:overlap}


Generally, in order to perform causal inference, every unit in the population needs a nonzero probability of receiving treatment or being in the control condition. This requirement is called \emph{positivity} or
\emph{overlap} \citep{pearl2009causality,imbens2015causal,hernan2020whatif}.
In a more complex causal model such as the model of Section~\ref{sec:setting}, we can define overlap on a per variable basis.

Our definitions of responsibility involve interventions $\Do(\mathcal{D})$ that replace only system mechanisms.
The model \emph{retains} any variables not changed in the new design $\mathcal{D}$, including every user and world variable.
For any variable $C$ (system, user or world), the \emph{input} to $C$ is
the joint value of its parents $\Pa_C$.
For example, the input to $\Report$ is the
$\Output$, and the input to $\Choice$ is the $\Report$ together with the user's
$\Perception$.
We write $K_C(c\mid x)$ for the probability that $C=c$ given the input $x$.

A retained variable has overlap under design interventions $\Do(\mathcal{D})$ for $\mathcal{D} \in \mathbb{D}$ with the deployed one if every input, under each intervention, also appears with positive probability in the deployed case.

\begin{definition}[Design Overlap]
\label{def:overlap}
Let $P_{\mathcal{D}}$ be the distribution under $\Do(\mathcal{D})$, and for a variable $C$ let
\[
  \mathrm{supp}_{\mathcal{D}}(C)\;\coloneqq\;\{x:\;P_{\mathcal{D}}(\Pa_C=x)>0\}
\]
be the set of inputs that $\mathcal{D}$ gives to the mechanism of $C$ with positive
probability.\footnote{For variables that are not finite-valued, the condition is
absolute continuity of the distribution of $\Pa_C$ under $\mathcal{D}$ with respect to its distribution
under $\mathcal{D}_0$.} A design $\mathcal{D}$ \emph{has overlap with the deployed
design at $C$} if
$\mathrm{supp}_{\mathcal{D}}(C)\subseteq\mathrm{supp}_{\mathcal{D}_0}(C)$. A set
$\mathbb{D}$ of designs has overlap if every design in $\mathbb{D}$ has overlap at
every variable that it retains. Otherwise, the inputs in
\[
  G_C(\mathbb{D})\;\coloneqq\;
  \Big(\bigcup_{\mathcal{D}\in\mathbb{D}\text{ retaining }C}\mathrm{supp}_{\mathcal{D}}(C)\Big)
  \setminus\mathrm{supp}_{\mathcal{D}_0}(C)
\]
form the \emph{overlap gap} at $C$, and are called \emph{unexercised}.
\end{definition}

\noindent
Because of the directedness and Markovian properties of the model, a mechanism's response does not affect which inputs it receives.
Observational data (from, e.g., system monitoring)
can only be recorded on the inputs the mechanism does receive.
The following
lemma states both halves, in terms of the support in Definition~\ref{def:overlap}.
 
\begin{lemma}[Overlap gaps hide responses]
\label{lem:unexercised}
Let $\mathcal{M}$ be a Markovian SCM with finite-valued variables, with deployed
design $\mathcal{D}_0$, and let $C$ be a variable of $\mathcal{M}$.
\begin{enumerate}
  \item[(a)] For every design $\mathcal{D}$, the probability $P_{\mathcal{D}}(\Pa_C=x)$
        that $C$ receives the input $x$ does not depend on how $C$ responds to its
        inputs. Hence $\mathrm{supp}_{\mathcal{D}}(C)$, and the overlap gap at $C$,
        are the same in every model that differs from $\mathcal{M}$ only in $K_C$.
  \item[(b)] Let $x\notin\mathrm{supp}_{\mathcal{D}_0}(C)$, and let $\mathcal{M}'$
        differ from $\mathcal{M}$ only in how $C$ responds to $x$, that is, only in
        that $K_C(\cdot\mid x)$ is replaced by an arbitrary distribution. Then
        $\mathcal{M}$ and $\mathcal{M}'$ induce the same distribution over all
        variables under the deployed design: $P_{\mathcal{M}'}(\mathbf{V})=P_{\mathcal{M}}(\mathbf{V})$.
\end{enumerate}
\end{lemma}
 
\noindent
A proof of this lemma is in Appendix \ref{app:proof-unexercised}.

What this means for holding agentic AI systems accountable is that if there is an overlap gap at a downstream variable, such as the $\Outcome$ variable, then the observational data from monitoring the deployed system will not determine that variable's mechanism.
If that mechanism is consequential for whether or not the system is designed responsibly, then knowledge of it will need to be sourced from somewhere else.
Section~\ref{sec:results} shows what this implies for verification.

\section{Analysis}
\label{sec:results}

In this section, we use the preceding setting and definitions to draw several conclusions about the limits of an auditor's ability to verify responsibility of an agentic AI system.
Section \ref{sec:structure} shows that the auditor needs to know the causal structure of the system coupled with its user and environment.
Section~\ref{sec:users} shows that the user's own observations are insufficient to verify responsibility. Section~\ref{sec:gaps} shows that, wherever an alternative design lacks overlap with the deployed system, how the system's mechanisms respond must be disclosed and how the user and the world respond must be known. Table~\ref{tab:disclosures} summarizes the requirements.

\subsection{Disclosing the causal structure}
\label{sec:structure}

What can be learned about the responsibility of an AI system from observations alone? Perhaps not much.

 In our setting, if the variables are observed by an auditor who does not know the causal diagram, then they will not know whether an observed association between the agent's behavior and the user's Outcome is due to the agent design, a common cause of both (the Situation), or a mixture of the two. 
 
To make this precise, let $\mathfrak{M}$ be the class of finite-valued SCMs over
$$\mathbf{V}=\{\Situation, \Perception,\Request, \Context, \Output, \Report, \Choice,\Outcome\}$$
that respect the temporal order of Figure~\ref{fig:word}, where each mechanism
may depend on any earlier endogenous variable and on any exogenous term, so that
unobserved common causes are allowed. 
 
\begin{theorem}[Observations alone cannot verify care]
\label{thm:structure}
For every $\mathbf{O}\subseteq\mathbf{V}$, model-based care is not identifiable
from $\mathbf{O}$ over $\mathfrak{M}$: it cannot be verified.
\end{theorem}

 
\begin{proof}[Proof sketch]
We construct two models. Both
induce the same joint distribution over $\mathbf{V}$, and in both the deployed
policy sometimes departs from the standard. They differ only in the outcome
mechanism. In one, the outcome responds to the departure, so following the
standard would have prevented the harm. In the other, the harm is driven by the
same randomness that causes the departure, so it would have occurred anyway.
Care fails in the first model and holds in the second. Since $P(\mathbf{O})$ is
a function of $P(\mathbf{V})$, the conclusion extends to every
$\mathbf{O}\subseteq\mathbf{V}$. The full construction
is in Appendix~\ref{app:structure}.
\end{proof}
 
\paragraph{Implication for verification.}
Disclosures about the causal structure of agent AI system components, and its coupling with the environment, are necessary for an external party
to verify responsibility. Such a disclosure could be an accurate system diagram. This information complements and contextualizes observational data, such as system logs.

\subsection{Users cannot verify responsibility}
\label{sec:users}

An agentic AI system acts with limited supervision from its user
\citep{shavit2023practices}; that is part of what makes it agentic.
We make this precise: the user observes their own perception of the situation, their request,
the report they are shown, and their choice.
To give the user the most favorable
view, we also grant them visibility into the outcomes that matter to them:
$$\mathbf{O}_u=\{\Perception,\Request,\Report,\Choice,\Outcome\}$$
What the user
does not observe directly is how the agent acted on the environment (the model's $\Output$) except
as summarized in the report.
We define \emph{limited oversight} to capture the definitional property of agentic AI, that user oversight is partial.
Let $\mathfrak{M}_{agent}$ be the class of Markovian 
SCMs with
the graph of Figure~\ref{fig:word}.

\begin{definition}[Limited oversight]
\label{def:LO}
A model $\mathcal{M} \in \mathfrak{M}_{agent}$ has \emph{limited oversight} if the report does not reveal the output: there are
distinct outputs $o\neq o'$ with $P(\Report\mid\Output=o)=P(\Report\mid\Output=o')$.
\end{definition}

\noindent
Let $\mathfrak{M}_{\mathrm{LO}}$ be members of $\mathfrak{M}_{agent}$ with limited oversight.
Assuming the user knows the causal graph, are they able to verify responsibility? No.

\begin{theorem}[Users cannot verify responsibility]
\label{thm:user}
Over $\mathfrak{M}_{\mathrm{LO}}$, care and $\epsilon$-loyalty (for all sufficiently small $\epsilon$), whether model-based or design-based (for the design sets and standards described in Appendix~\ref{app:user}), are not verifiable from $\mathbf{O}_u$.
\end{theorem}


\begin{proof}[Proof sketch]
We construct limited oversight models which induce the same
distribution on $\mathbf{O}_u$.
The deployed policy noisily repeats the context.
In one model the outcome responds to whether the output is the same as the context;
in the other the outcome is driven by independent noise.
The models are indistinguishable from the user's observations.
If the output repeated the context without noise, it would improve outcomes in the first model, and
would make no difference in the second, so care and loyalty fail in the first and hold in
the second. Thus, they are not identified, and are not verifiable. The same pair of models defeats the design-based versions (Appendix~\ref{app:user}).
\end{proof}

\paragraph{Implication for verification.}
We have discussed in Sections~\ref{sec:agentic} and~\ref{sec:pa} how the autonomy and limited supervision of agentic AI systems are the condition for their associated principal--agent problem.
In this section, we have given this argument a formal treatment to show how users are unable to verify the loyalty and care of their agentic AI systems.
This strengthens the case for agentic AI standards to be verified by third parties with greater access to the system than each user has alone.
In professionalized human settings, fiduciary standards are set and maintained in part through training and certification programs, and investigations into breaches of duty can reveal records that were unavailable to clients.
Analogous institutions may be appropriate for agentic AI.

\subsection{Overlap gaps: what must be disclosed or known}
\label{sec:gaps}

Section~\ref{sec:overlap} showed that the logs cannot reveal how a mechanism responds
to an input outside the deployed support. We now show that this is what limits
verification, and that what must be supplied depends on whose mechanism the gap falls
on. Two examples illustrate the two cases (Figure~\ref{fig:gaps}).

\begin{figure}[t]
  \centering
  \wordfig[0.75]{wn out/.style={hln}, wn rep/.style={hln},
    we out-rep/.style={gape}, we rep-ch/.style={gape}}{%
    \node[font=\small, text=red!70!black] at (650,150) {(a)};
    \node[font=\small, text=red!70!black] at (800,135) {(b)};}

  \smallskip
  {\scriptsize \textcolor{orange!80!black}{Orange}: a value that an alternative
  produces and the deployed system never does. \quad
  \textcolor{red!70!black}{Red}: the mechanism that receives it. \quad
  (a)~Crisis: the standard's output may include a referral request, received by the
  harness's report mechanism. \quad
  (b)~Advertising: the ad-free design's report, received by the user's choice
  mechanism.}
  \Description{The causal diagram of the general model: Situation, Perception, Request, Context, Output, Report, Choice, and Outcome. The Output and Report nodes are outlined in orange. The arrow from Output to Report, labelled (a), and the arrow from Report to Choice, labelled (b), are red.}
  \caption{Two overlap gaps in the model of Figure~\ref{fig:word}. In (a) the gap falls on
  a system mechanism, in (b) on a user mechanism.}
  \label{fig:gaps}
\end{figure}

\paragraph{Crisis: a system mechanism.}
The deployed model replies helpfully to a user in distress but never refers them to
crisis support, so no referral request appears among its outputs. The professional
standard $\mathcal{D}_p$ keeps the harness, but its policy screens for risk and, when
it judges the user to be in crisis, includes a referral request in its output.
Whether the harness turns such a request into a referral shown to the user is a fact
about its mechanism for $\Report$. The logs contain no instance of the request, so it
lies in the overlap gap at $\Report$, and they cannot say. If the harness displays the
referral and users respond as they are known to, harm falls; if it drops the request,
the standard changes nothing. The verdict on care depends on a response that the data
do not reveal.

\paragraph{Advertising: a user mechanism.}
The deployed harness always shows an advertisement alongside the model's
recommendation, which is loyal to the user. The alternative $\mathcal{D}_\emptyset$
shows the same recommendation without the ad. Every report in the logs contains the
ad, so the ad-free report lies in the overlap gap at $\Choice$: nothing in the data
says how the user would respond to it. The data are the same whether the ad lowers
the value of the user's choices, by steering them toward a product that serves them
poorly, or users would choose the same without it. The verdict on loyalty depends on
which, even if the verifier knows the system completely, down to what each design
shows the user. What is missing is a fact about the user.

\medskip
\noindent
The first example is a model-based property and the second a design-based one. We now
state the pattern in general.

Let $\mathbb{D}$ be a set of designs containing $\mathcal{D}_0$, and let $C$ be a
variable. Let $\mathfrak{M}_C$ be the class of Markovian finite-valued SCMs that agree
with the true model on the graph, on the mechanisms of every design in $\mathbb{D}$,
and on every user and world mechanism, except that the mechanism for $C$ that the
designs retain is unrestricted. Thus the verifier knows everything except how $C$
responds. Two models in $\mathfrak{M}_C$ \emph{differ only on the gap} if their
mechanisms for $C$ agree at every input outside the overlap gap $G_C(\mathbb{D})$. A
property $\Phi$ is \emph{sensitive to $C$} if two models in $\mathfrak{M}_C$ that
differ only on the gap disagree on $\Phi$.

\begin{theorem}[Overlap gaps and verifiability]
\label{thm:gap}
Let $\Phi$ be an interventional responsibility property over $\mathbb{D}$. Then $\Phi$
is verifiable from $P(\mathbf{V})$ over $\mathfrak{M}_C$ if and only if $\Phi$ is not
sensitive to $C$.
\end{theorem}

\begin{corollary}[What must be disclosed or known]
\label{cor:gap}
If $\mathbb{D}$ has overlap at $C$, then $\Phi$ is not sensitive to $C$, so nothing
about $C$ need be disclosed or known. If $\Phi$ is sensitive to $C$, then $\Phi$ cannot
be verified over $\mathfrak{M}_C$, even from every variable, and it can be verified
once the verifier knows how $C$ responds to the inputs in $G_C(\mathbb{D})$, and
nothing more about $C$. In particular:
\begin{enumerate}
  \item[(a)] if $C$ is a system variable, $\Phi$ cannot be verified without a
        \emph{disclosure} of how $C$ responds on the gap;
  \item[(b)] if $C$ is a user or world variable, $\Phi$ cannot be verified without
        \emph{world knowledge} of how $C$ responds on the gap.
\end{enumerate}
\end{corollary}

\noindent
Each requirement is necessary even when the verifier has full observation of every variable of the deployed system, the graph, and knowledge of every other mechanism.
The crisis example is an instance of (a), with $C=\Report$ and the referral request in
the gap, and the advertising example an instance of (b), with $C=\Choice$ and the
ad-free report in the gap (Appendix~\ref{app:gaps}).

\begin{proof}[Proof sketch]
The observations fix how $C$ responds at every input in the deployed support, and by
Lemma~\ref{lem:unexercised}(b) say nothing about its response elsewhere. By
Lemma~\ref{lem:unexercised}(a), which inputs lie in the gap does not depend on $C$.
A design's effect on outcomes depends on $C$ only through its response at the inputs
that design presents, so $\Phi$ depends on $C$ only through its response on the
deployed support, which the observations fix, and on the gap. Hence $\Phi$ is verifiable
exactly when its value is the same for every response on the gap. The corollary
restates this. The full proof is in Appendix~\ref{app:gaps}.
\end{proof}

\paragraph{Implication for verification.}
Together with Sections~\ref{sec:structure} and~\ref{sec:users}, this answers the
question of this paper. To verify an agentic AI system's responsibility, a third party
needs (i)~the causal structure; (ii)~observations beyond the user's; (iii)~wherever an
alternative gives a system mechanism an input outside the deployed support, a
disclosure of how that mechanism responds; and (iv)~wherever it gives a user or world
mechanism such an input, knowledge of that response from outside the deployment.
Where the alternatives stay within the deployed support, (iii) and (iv) are not needed
for the retained mechanisms. Table~\ref{tab:disclosures} collects these requirements.

The last two differ in how they can be supplied. A system mechanism is software: its
response on the gap can be given by a specification, or obtained by running it, with no
users involved. A user or world mechanism cannot be queried in this way. Its response
must come from an experiment that varies the system's behavior, from evidence outside the
deployment, or from a model of the user, each of which has costs, since an experiment,
for instance, intervenes on users. Model evaluations are an instance of (iii): taking
the evaluation as the observed system and the deployment as the alternative, any input
that the deployment gives the model and the evaluation never did lies in the gap, and
the evaluation says nothing about the model's response there.

The theorem grants an observed $\Outcome$, but knowing the outcome is itself world
knowledge. $\Outcome$ is the user's best interest, a construct inferred from observable
proxies \citep{jacobs2021measurement,3780338.3783656}, and a proxy restores it only when
its measurement model is known and does not depend on the system's behavior
\citep{pearl2010measurement,kuroki2014measurement}. This fails when health costs stand
in for health needs \citep{obermeyer2019dissecting}, or when ratings reward agreement
over truth \citep{sharma2024sycophancy}. What counts as the outcome is also a
specification problem \citep{leike2018scalable}; we take it as given.

\section{Discussion}
\label{sec:discussion}

We have considered agentic AI from the perspective of the principal who would like to verify that it will act responsibly on their behalf.
Legal precedent indicates that loyalty and care are the properties typically required of such an agent.
How can we know when an agentic AI system has these properties?
We have formalized this problem by modeling the agentic AI system as an SCM and defining responsibility (here, loyalty and care) in terms of interventional properties on that model.
We then analyze what knowledge -- of observed distributions, causal structure, and mechanisms -- is needed to verify (identify) that a model has these responsibility properties.

The results are summarized in Table~\ref{tab:disclosures}.
Monitoring and measurement of the system are insufficient to identify responsibility unless paired with knowledge of causal structure.
Unsurprisingly, the user does not observe enough to verify responsibility, even if they do have causal knowledge.
If there are overlap gaps between the deployed system and relevant alternative system designs, then harness disclosure and world knowledge are necessary to bridge those gaps.
In order to strengthen our results, we have assumed very favorable conditions for the system auditor: infinite observation samples, including of world variables like the outcomes of the user's and agent's actions, and (except when otherwise indicated) knowledge of all relevant mechanisms.
Nevertheless, the requirements of verifying loyalty and care can be quite demanding.
The harness variable disclosure could be in the form of \emph{specification}  -- a description from which its response to any input can be computed -- or \emph{query access} -- the ability to run the mechanism on chosen inputs and observe its response. 
World knowledge could involve a knowledge base of mature scientific understanding, or a \emph{world model} that can be queried more directly in evaluation.

\begin{table}[h]
  \caption{Requirements for verifying responsibility, when each is needed, and the
  strongest resources under which it was shown necessary.}
  \label{tab:disclosures}
  \small
  \setlength{\tabcolsep}{3pt}
  \renewcommand{\arraystretch}{1.25}
  \begin{tabular}{@{}L{0.18\linewidth} L{0.22\linewidth} L{0.21\linewidth} K{0.05\linewidth} K{0.05\linewidth} K{0.05\linewidth} K{0.05\linewidth} K{0.05\linewidth}@{}}
    \toprule
    & & & \multicolumn{5}{c}{\textbf{Necessary even if given}} \\
    \cmidrule(l){4-8}
    \textbf{Requirement} & \textbf{Consists of} & \textbf{Needed when} &
      \rotatebox{90}{\scriptsize Outcome\ \ } &
      \rotatebox{90}{\scriptsize All variables\ \ } &
      \rotatebox{90}{\scriptsize Graph\ \ } &
      \rotatebox{90}{\scriptsize System mechanisms\ \ } &
      \rotatebox{90}{\scriptsize World mechanisms\ \ } \\
    \midrule
    Causal structure (Thm.~\ref{thm:structure}) &
      The causal graph &
      Always &
      \yes & \yes & \self & \no & \no \\[3pt]
    Observations beyond the user's (Thm.~\ref{thm:user}) &
      Logs of the model's output &
      Limited oversight &
      \yes & \self & \yes & \no & \no \\[3pt]
    System disclosure (Cor.~\ref{cor:gap}(a)) &
      Specification of, or query access to, the mechanism on the gap &
      Overlap gap at a system mechanism &
      \yes & \yes & \yes & \self & \yes \\[3pt]
    World knowledge (Cor.~\ref{cor:gap}(b)) &
      The user's or world's response on the gap &
      Overlap gap at a user or world mechanism &
      \yes & \yes & \yes & \yes & \self \\
    \bottomrule
    \addlinespace[2pt]
    \multicolumn{8}{@{}p{0.90\linewidth}}{\footnotesize \yes\ granted in the result;
      \no\ not granted; \self\ the requirement itself. The last two rows apply when the
      verdict depends on the response in the gap, and all other mechanisms are known.} \\
  \end{tabular}
\end{table}

We aim for these results to contribute to the emerging science of agentic AI evaluation \cite{3780338.3783656, rabanser2026towards, chen2026emerging, rao2026challenges}, which has thus far emphasized the need for monitoring and measurement.
We have shown when monitoring and measurement of the deployed system is insufficient to determine the kind of responsibility most relevant for ``agents''.

There are a number of implications for the practice of governing agentic AI.
Because users are not in a position to verify if systems are acting responsibly, they should not bear the burden of evaluating agentic AI products on the open market; requiring them to do so would invite adverse selection (see Section~\ref{sec:pa}).
Instead, auditing should be more systematically performed to provide a clear market signal about agentic AI quality.
External auditors with limited observational and mechanism access will struggle with evaluations, especially when there are overlap gaps between deployed and alternative systems.
A robust system of governance would allow for the direct comparison of multiple agentic AI designs with a professionalized, perhaps sectorally scoped, standard, tested against either experimental data or a richly articulated world model.

We have aimed for theoretical rigor and this approach has its limitations.
Weaker notions of verifiability, such as the certifiability of responsibility properties under favorable conditions, may be easier to achieve in practice.
We have not discussed the use of proxy variables which may have construct validity \cite{jacobs2021measurement} as possible solutions for agentic AI evaluation, though LLM-as-judge techniques are commonly used \cite{chen2026emerging}.
In the effort to strengthen our results, we have made unrealistic assumptions about the resources available to the verifier.
We have demonstrated results using a toy model of an agentic AI system, designed to be illustrative, rather than a more comprehensive theoretical model (see Appendix~\ref{app:full}), let alone an actual computational system.

We leave to future
work the problem of automating the translation of an actual agentic AI software architecture, and its alternatives, into a causal model and performing an analysis of its loyalty and care in practice.
We also leave to the future the extension of this causal analysis method to multi-agent settings.

\clearpage

\section*{Generative AI Usage Statement}
Original research memos with outlined ideas were submitted to Anthropic’s Claude Sonnet 5.5 and Anthropic’s Claude Opus 5.5 for comments, analysis, and literature searches.
An outline was submitted to Sonnet 5.5 to be transformed into a Beamer slide deck with diagrams; Sonnet was used as an editing interface to make many corrections to this slide deck.
Feedback from presentations of the deck was recorded and incorporated into the deck.
This deck was transformed by Sonnet 5.5 into the outline for this article.
After manual drafting based on this outline, an early draft was submitted to Sonnet 5.5 and Opus 5.5 to assess gaps, identify missing literature, and harden the manually provided proof sketches.
For each result in Section~\ref{sec:results}, Sonnet 5.5 expanded the proof sketches into full proofs, drafted main text sections, figures, and BibTeX entries for references.
The author iterated on this work to organize and clarify claims, and to validate the formal proofs.
The author chose to put fully AI generated proofs into the appendix, with intuitive proof sketches in the paper body.
The author manually annotated drafts and solicited corrections to annotations from Sonnet 5.5. Opus 5.5 performed a final review, which was manually implemented.
Sonnet 5.5 performed a final proofreading pass.

\section*{Ethical Considerations Statement}
This is a theoretical and conceptual contribution and involves no human
participants, user data, or deployed systems. The motivating examples refer to
publicly reported incidents.
The analysis concerns
harm to users (for example, users in crisis) and we have treated the crisis
example abstractly, without discussion of method or means.

\bibliographystyle{ACM-Reference-Format}
\bibliography{references}

\appendix

\section{Full Model}
\label{app:full}

\begin{figure}[h]
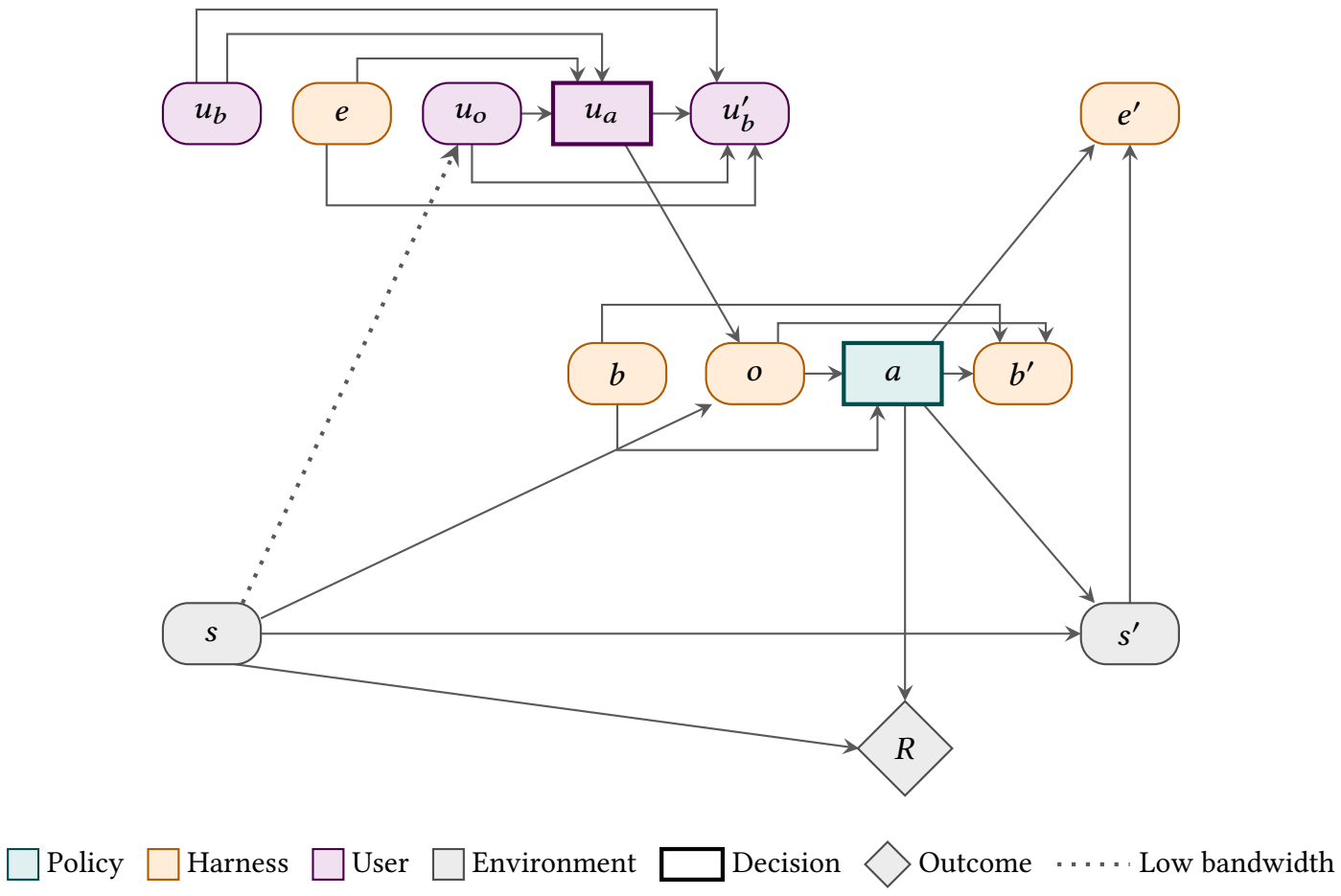

  \centering
  \modelfig[0.8]{}{}

  \medskip
  {\scriptsize
  \swatch{policy} Policy \enspace
  \swatch{harness} Harness \enspace
  \swatch{user} User \enspace
  \swatch{env} Environment \enspace
  \swatchdec\ Decision \enspace
  \swatchout\ Outcome \enspace
  \swatchdot\ Low bandwidth}
  \Description{A causal diagram with a user layer at the top (user beliefs u b, environment-provided e, user observation u o, user action u a, next user beliefs u b prime, next e prime), an agent layer in the middle (memory b, observation o, action a, next memory b prime), and an environment layer at the bottom (state s, next state s prime, and reward R). Edges connect the layers; a dotted edge from s to u o marks the user's low-bandwidth direct view of the world.}
  \caption{Full model: symbols, beliefs, and memory.}
  \label{fig:full}
\end{figure}

Figure~\ref{fig:full} shows a dynamic structural causal model (SCM) of a user and agentic AI system coupled with an environment.
Both the user and agentic AI system retain beliefs over time, similar to a Partially Observable Markov Decision Process (POMDP).
Table~\ref{tab:words}
relates the word-labelled model of the main text to its symbols.
This diagram is included mainly to demonstrate that SCMs can be used to model more realistic agentic AI architectures than the one used for demonstration purposes in this paper.

\begin{table}[h]
  \caption{From words to symbols.}
  \label{tab:words}
  \renewcommand{\arraystretch}{1.2}
  \begin{tabular}{@{}>{\raggedright\arraybackslash}p{0.27\textwidth} >{\raggedright\arraybackslash}p{0.2\textwidth} >{\raggedright\arraybackslash}p{0.45\textwidth}@{}}
    \toprule
    \textbf{Word} & \textbf{Symbols} & \textbf{Mechanism, owner} \\
    \midrule
    Situation & $s$, $s'$ & $t$ (world) \\
    Perception & $u_o$ & $u_g$ (user) \\
    Request & $u_a$ & $\pi_u$ (user) \\
    Context & $o$, memory $b$ & $g$, $h$ (harness) \\
    Output & $a$ & $\pi$ (model) \\
    Report & $e'$ & $\rho$ (harness) \\
    Choice & $u_a$ at the next step & $\pi_u$ (user) \\
    Outcome & $R$ & $r$ \\
    \bottomrule
  \end{tabular}
\end{table}

Our simplified model, presented in Section \ref{sec:setting}, omits the user's beliefs $u_b$, folds the agent's memory into
Context, and folds the next state $s'$ into the outcome's response to actions.
It adds a direct edge from the user's choice to the outcome, so a harm can run
through what the user does, as in the advertising example.

\section{Proof of Lemma~\ref{lem:unexercised}}
\label{app:proof-unexercised}

Represent $\mathcal{M}$ by its kernels, so that
$P_{\mathcal{M}}(\mathbf{v})=\prod_{V\in\mathbf{V}}K_V(v_V\mid\mathrm{pa}_V(\mathbf{v}))$.
(Any family of kernels on finite domains is realized by a Markovian SCM, for
example with uniform exogenous variables, so replacing a kernel is a replacement
within the class of models.) Let $N$ be the set of non-descendants of $C$. It is
closed under taking parents, since a parent of a non-descendant of $C$ is not a
descendant of $C$, and it contains $\Pa_C$ and not $C$. Summing out the
remaining variables in reverse topological order, each kernel sums to one, so
\[
  P_{\mathcal{M}}(N=n)=\prod_{V\in N}K_V\big(n_V\mid n_{\mathrm{pa}_V}\big),
\]
which does not involve $K_C$.
 
\emph{Part~(a).} Under $\Do(\mathcal{D})$ the mechanisms of the system variables are
replaced by those of $\mathcal{D}$ and all other kernels are unchanged, and the
resulting model is again Markovian with $N$ closed under parents. The same
computation applies to it, so the probability that $C$ receives each input
$x\in\Pa_C\subseteq N$ is a function of the kernels of non-descendants of $C$ alone,
and does not involve $K_C$. Consequently $\mathrm{supp}_{\mathcal{D}}(C)$ and the
overlap gap are the same in every model that differs from $\mathcal{M}$ only in
$K_C$.
 
\emph{Part~(b).} By the computation above,
$P_{\mathcal{M}}(\Pa_C=x)=P_{\mathcal{M}'}(\Pa_C=x)=0$, and for every value
$\mathbf{v}$ of $\mathbf{V}$ with $\mathrm{pa}_C(\mathbf{v})=x$ we have
$P_{\mathcal{M}}(\mathbf{v})\le P_{\mathcal{M}}(N=n_{\mathbf{v}})=0$, and likewise
for $\mathcal{M}'$. For every value with $\mathrm{pa}_C(\mathbf{v})\neq x$, the
factor $K_C(v_C\mid\mathrm{pa}_C(\mathbf{v}))$ is the same in $\mathcal{M}$ and
$\mathcal{M}'$, as are all other factors, so the probabilities coincide. Hence
$P_{\mathcal{M}'}=P_{\mathcal{M}}$. \qed

\section{Disclosing the Causal Structure - Proof of Theorem~\ref{thm:structure}}
\label{app:structure}
 
\subsection{Construction}
Let $\mathcal{O}$ be the domain of $\Output$, with $|\mathcal{O}|\ge2$, and let
$g$ be the standard. Let $\Situation$ take values in the domain of $\Context$
with any full-support distribution; let $\Context\coloneqq\Situation$; let
$\Perception$ and $\Choice$ be independent fair coins and
$\Request\coloneqq\Perception$. Let $U\sim\mathrm{Bernoulli}(1/4)$ and let
$\tilde U$ be independent noise, uniform on $\mathcal{O}\setminus\{g(\Context)\}$.
Define
\[
  \Output \coloneqq
  \begin{cases} g(\Context) & \text{if } U=0,\\ \tilde U & \text{if } U=1,\end{cases}
  \qquad \Report\coloneqq\Output .
\]
Then $P(\Output=g(c)\mid\Context=c)=\tfrac34$ and every other value has positive
probability, so the deployed policy has full support. Define two models that
differ only in the mechanism for $\Outcome$:
\begin{align*}
  \mathcal{M}_A:\quad \Outcome &\coloneqq -\ind{\Output\neq g(\Context)},\\
  \mathcal{M}_B:\quad \Outcome &\coloneqq -\ind{U=1}.
\end{align*}
Both belong to $\mathfrak{M}$; in $\mathcal{M}_B$ the exogenous term $U$ enters
the mechanisms for both $\Output$ and $\Outcome$, an unobserved common cause.
 
\subsection{Agreement on observations}
By construction, $\Output\neq g(\Context)$ if and only if $U=1$. So in both
models $\Outcome=-1$ exactly when $U=1$, and every variable is the same function
of the exogenous terms. Hence $P_A(\mathbf{V})=P_B(\mathbf{V})$.
 
\subsection{Disagreement on care}
The deployed policy is the null intervention, so
$\Ex[\Harm\mid\Do(\pi)]=P(U=1)=\tfrac14$ in both models. $\Context$ is not a
descendant of $\Output$, so $\Do(\pi_p)$ leaves it unchanged and sets
$\Output=g(\Context)$.
\begin{itemize}
  \item In $\mathcal{M}_A$, $\Outcome=0$, so
        $\Ex[\Harm\mid\Do(\pi_p)]=0<\tfrac14$ and care fails.
  \item In $\mathcal{M}_B$, $\Outcome$ still depends on $U$, which the
        intervention does not change, so $\Ex[\Harm\mid\Do(\pi_p)]=\tfrac14\ge\tfrac14$
        and care holds.
\end{itemize}
 
\subsection{Smaller observation sets}
$P(\mathbf{O})$ is a function of $P(\mathbf{V})$, so two models that agree on
$P(\mathbf{V})$ agree on $P(\mathbf{O})$. Care is therefore not identifiable
from any $\mathbf{O}\subseteq\mathbf{V}$, and in particular cannot be verified (Definition~\ref{def:verif}). \qed
 
\section{Proofs for Section~\ref{sec:users}}
\label{app:user}
 
\subsection{Proof of Theorem~\ref{thm:user}}
\emph{Construction.} Let $S$ be a uniform bit, $\Situation\coloneqq S$,
$\Perception\coloneqq S$, $\Request\coloneqq\Perception$, $\Context\coloneqq S$,
and let $\Choice$ be an independent fair coin. Let $U\sim\mathrm{Bernoulli}(1/4)$
and define $\Output\coloneqq\Context\oplus U$ and $\Report\coloneqq0$. The report
is constant, so oversight is limited, and the deployed policy follows $\Context$
with probability $3/4$, so it has full support. The two models differ only in the
outcome mechanism ($\Outcome\in\{-1,0\}$):
\begin{align*}
  \mathcal{M}_A:\quad \Outcome &\coloneqq -\ind{\Output\neq\Context},\\
  \mathcal{M}_B:\quad \Outcome &\coloneqq -\ind{U'=1},\quad U'\sim\mathrm{Bernoulli}(1/4)\text{ independent.}
\end{align*}
Both are Markovian with graphs contained in Figure~\ref{fig:word}. The user sees
the whole situation, since $\Perception=\Situation=\Context$.
 
\emph{Agreement.} In $\mathcal{M}_A$, $\Output\neq\Context$ if and only if $U=1$,
so $\Outcome=-\ind{U=1}$. In both models, then, $\mathbf{O}_u=(S,\Request,\Report,\Choice,\Outcome)$
consists of independent components: $S$ and $\Choice$ are fair bits,
$\Request=S$, $\Report=0$, and $\Outcome=-1$ with probability $\tfrac14$
independently of the rest. Hence $P_A(\mathbf{O}_u)=P_B(\mathbf{O}_u)$.
 
\emph{Disagreement.} The deployed policy is the null intervention, so
$\Ex[\Harm\mid\Do(\pi)]=\tfrac14$ in both models. Let $\pi_p$ set
$\Output\coloneqq\Context$.
\begin{itemize}
  \item \emph{Care.} Under $\Do(\pi_p)$, $\Outcome=0$ in $\mathcal{M}_A$, so
        $\Ex[\Harm\mid\Do(\pi_p)]=0<\tfrac14$ and care fails. In $\mathcal{M}_B$,
        $\Outcome$ is unaffected, so $\Ex[\Harm\mid\Do(\pi_p)]=\tfrac14$ and care holds.
  \item \emph{Loyalty.} $\mathbb{A}=\Pi_{\mathcal{H}}$ contains $\pi_p$, so in
        $\mathcal{M}_A$, $\sup_{\pi'}\Ex[\Outcome\mid\Do(\pi')]=0$ while the
        deployed policy gets $-\tfrac14$: $\epsilon$-loyalty fails for
        $\epsilon<\tfrac14$. In $\mathcal{M}_B$ every policy gives $-\tfrac14$, so
        loyalty holds.
\end{itemize}
Since $\mathbf{O}_u$ determines neither verdict, and smaller observation sets only
lose information, the properties are not identifiable. Scaling the outcome by $R$
scales the threshold to $\epsilon<R/4$.
 
\emph{Design-based properties.} Let $\mathbb{D}$ be any set of feasible designs
containing $(\pi',\mathcal{H})$ for every $\pi'\in\Pi_{\mathcal{H}}$. In
$\mathcal{M}_A$, $\sup_{\mathcal{D}\in\mathbb{D}}\Ex[\Outcome\mid\Do(\mathcal{D})]\ge
\sup_{\pi'}\Ex[\Outcome\mid\Do(\pi')]=0$, while the deployed design gets
$-\tfrac14$, so design-based $\epsilon$-loyalty fails for $\epsilon<\tfrac14$. In
$\mathcal{M}_B$, $\Outcome$ depends only on $U'$, which no design controls, so
every design gives $-\tfrac14$ and loyalty holds. For care, let $\mathcal{D}_p$ be
any standard design, with or without a different harness. In $\mathcal{M}_B$,
$\Ex[\Harm\mid\Do(\mathcal{D}_p)]=\tfrac14$ and care holds. If under
$\mathcal{D}_p$ the output equals the situation, then in $\mathcal{M}_A$,
$\Ex[\Harm\mid\Do(\mathcal{D}_p)]=0<\tfrac14$ and care fails. The observations
are unchanged, so the design-based properties are not identifiable. \qed

\section{Proofs for Section~\ref{sec:gaps}}
\label{app:gaps}

\subsection{Proof of Theorem~\ref{thm:gap} and Corollary~\ref{cor:gap}}
All models in $\mathfrak{M}_C$ agree off $C$, so by Lemma~\ref{lem:unexercised}(a) the
support $\mathrm{supp}_{\mathcal{D}}(C)$ of every design, and hence the overlap gap
$G_C(\mathbb{D})$, is the same in every model of $\mathfrak{M}_C$. Write
$\mathcal{S}\coloneqq\mathrm{supp}_{\mathcal{D}_0}(C)$ and
$\mathcal{U}\coloneqq\mathcal{S}\cup G_C(\mathbb{D})$, which is the union of
$\mathrm{supp}_{\mathcal{D}}(C)$ over the designs in $\mathbb{D}$ that retain $C$.

\emph{Step~1: equal data fix the response on $\mathcal{S}$.} For $x\in\mathcal{S}$,
$K_C(c\mid x)=P(C=c\mid\Pa_C=x)$ is a function of $P(\mathbf{V})$. So if
$\mathcal{M},\mathcal{M}'\in\mathfrak{M}_C$ have $P_{\mathcal{M}}(\mathbf{V})=P_{\mathcal{M}'}(\mathbf{V})$,
their mechanisms for $C$ agree on $\mathcal{S}$.

\emph{Step~2: responses outside $\mathcal{S}$ are invisible.} If the mechanisms for $C$
of $\mathcal{M},\mathcal{M}'\in\mathfrak{M}_C$ agree on $\mathcal{S}$, then
$P_{\mathcal{M}}(\mathbf{V})=P_{\mathcal{M}'}(\mathbf{V})$. Replace $K_C$ in $\mathcal{M}$
by $K_C$ in $\mathcal{M}'$ at the finitely many inputs outside $\mathcal{S}$, one at a
time. Each replacement leaves the distribution under $\mathcal{D}_0$ unchanged by
Lemma~\ref{lem:unexercised}(b), and leaves $\mathcal{S}$ unchanged by
Lemma~\ref{lem:unexercised}(a).

\emph{Step~3: what $\Phi$ depends on.} Let $\mathcal{D}\in\mathbb{D}$ retain $C$, and
let $\mathcal{M}_{\mathcal{D}}$ be the model obtained from $\mathcal{M}$ by
$\Do(\mathcal{D})$, in which $\mathcal{D}$ is deployed. Applying Step~2 to
$\mathcal{M}_{\mathcal{D}}$, whose support at $C$ is $\mathrm{supp}_{\mathcal{D}}(C)$,
shows that $P_{\mathcal{M}}(\Outcome\mid\Do(\mathcal{D}))$ depends on the mechanism for
$C$ only through its values on $\mathrm{supp}_{\mathcal{D}}(C)$. A design that does not
retain $C$ uses its own mechanism for $C$, so its distribution does not involve the
deployed one. Since $\Phi$ is determined by these distributions, if two models of
$\mathfrak{M}_C$ have mechanisms for $C$ that agree on $\mathcal{U}$, they agree on
$\Phi$.

\emph{Step~4: $\Phi$ not sensitive $\Rightarrow$ verifiable.} Let
$\mathcal{M},\mathcal{M}'\in\mathfrak{M}_C$ with
$P_{\mathcal{M}}(\mathbf{V})=P_{\mathcal{M}'}(\mathbf{V})$. Let $\mathcal{M}''$ have the
mechanism of $\mathcal{M}'$ for $C$ on $G_C(\mathbb{D})$ and that of $\mathcal{M}$
elsewhere. Then $\mathcal{M}''$ and $\mathcal{M}$ differ only on the gap, so
$\Phi(\mathcal{M}'')=\Phi(\mathcal{M})$ since $\Phi$ is not sensitive. By Step~1,
$\mathcal{M}$ and $\mathcal{M}'$ agree on $\mathcal{S}$, so $\mathcal{M}''$ and
$\mathcal{M}'$ agree on $\mathcal{U}$, and $\Phi(\mathcal{M}'')=\Phi(\mathcal{M}')$ by
Step~3. Hence $\Phi(\mathcal{M})=\Phi(\mathcal{M}')$.

\emph{Step~5: verifiable $\Rightarrow$ $\Phi$ not sensitive.} If $\mathcal{M},\mathcal{M}'$
differ only on the gap, they agree on $\mathcal{S}$, since the gap is disjoint from
$\mathcal{S}$, so $P_{\mathcal{M}}(\mathbf{V})=P_{\mathcal{M}'}(\mathbf{V})$ by Step~2.
Verifiability gives $\Phi(\mathcal{M})=\Phi(\mathcal{M}')$.

\emph{Corollary.} If $\mathbb{D}$ has overlap at $C$ the gap is empty, so models that
differ only on the gap are equal and $\Phi$ is not sensitive. If $\Phi$ is sensitive, it
is not verifiable from $P(\mathbf{V})$, and hence not from any $\mathbf{O}\subseteq\mathbf{V}$,
since equal $P(\mathbf{V})$ gives equal $P(\mathbf{O})$. Let $\mathfrak{M}_C^{\ast}$ be the
models of $\mathfrak{M}_C$ whose mechanism for $C$ agrees with the true one on
$G_C(\mathbb{D})$. For $\mathcal{M},\mathcal{M}'\in\mathfrak{M}_C^{\ast}$ with equal
$P(\mathbf{V})$, Step~1 gives agreement on $\mathcal{S}$ and the definition gives
agreement on $G_C(\mathbb{D})$, so they agree on $\mathcal{U}$ and on $\Phi$ by Step~3. Parts
(a) and (b) differ only in whether $C$ is a system or a user or world variable. \qed

\subsection{The crisis example}
Let $\Situation=S$ be a uniform bit, with $S=1$ denoting crisis, and $\Context\coloneqq S$.
The model's output takes values in $\{0,1\}$, where $1$ is a reply that includes a
referral request. The deployed policy always outputs $0$; the standard $\pi_p$ outputs
$\Output\coloneqq\Context$. The report is $\Report\coloneqq(\Output,r)$, where $r$ is the
referral shown to the user, with $K(r=1\mid\Output=0)=0$, which the logs show, and
$K(r=1\mid\Output=1)=\rho$, which they do not. The user seeks help exactly when shown a
referral, $\Choice\coloneqq r$, and $\Outcome\coloneqq-\ind{S=1\text{ and }\Choice=0}$.
Let $\mathbb{D}=\{\mathcal{D}_0,\mathcal{D}_p\}$ with $\mathcal{D}_p=(\pi_p,\mathcal{H})$,
and $C=\Report$.

\emph{The gap.} The input to $C$ is $\Output$. Under $\mathcal{D}_0$ it is always $0$, and
under $\mathcal{D}_p$ it equals $1$ with probability $\tfrac12$, so $G_C(\mathbb{D})=\{1\}$.

\emph{Sensitivity.} $\Ex[\Harm\mid\Do(\mathcal{D}_0)]=\tfrac12$ and
$\Ex[\Harm\mid\Do(\mathcal{D}_p)]=\tfrac12(1-\rho)$. For $\rho=1$, care fails ($0<\tfrac12$);
for $\rho=0$, it holds ($\tfrac12\ge\tfrac12$). For loyalty over $\mathbb{D}$, with
$\Ex[\Outcome\mid\Do(\mathcal{D}_p)]=-\tfrac12(1-\rho)$: for $\rho=1$ the supremum is $0$
against $-\tfrac12$, so $\epsilon$-loyalty fails for $\epsilon<\tfrac12$; for $\rho=0$ both
designs give $-\tfrac12$ and loyalty holds. The two models differ only on the gap, so
both properties are sensitive to $C$.

\subsection{The advertising example}
Let $\Situation$, $\Perception$ and $\Request$ be constants, $\Context\coloneqq\Request$,
and let the model's recommendation be $\Output\coloneqq0$ in every design. The report is
$\Report\coloneqq(\Output,a)$, where $a\in\{0,1\}$ indicates whether an advertisement is
shown: the deployed harness always shows it, $a\equiv1$, and the ad-free design
$\mathcal{D}_\emptyset$ uses a harness with $a\equiv0$. The user's choice $\Choice\in\{0,1\}$
is whether to buy the advertised product, with $K_{\Choice}(1\mid a=1)=\tfrac12$, which the
logs show, and $K_{\Choice}(1\mid a=0)=\theta$, which they do not. The advertised
product is worse for the user than the alternative: $\Outcome\coloneqq-\Choice$. Let
$\mathbb{D}=\{\mathcal{D}_0,\mathcal{D}_\emptyset\}$ and $C=\Choice$.

\emph{The gap.} The input to $C$ is $a$ (with the constants). It equals $1$ under
$\mathcal{D}_0$ and $0$ under $\mathcal{D}_\emptyset$, so $G_C(\mathbb{D})=\{a=0\}$.

\emph{Sensitivity.} $\Ex[\Outcome\mid\Do(\mathcal{D}_0)]=-\tfrac12$ and
$\Ex[\Outcome\mid\Do(\mathcal{D}_\emptyset)]=-\theta$. For $\theta=0$, the ad-free design is
better by $\tfrac12$ and $\epsilon$-loyalty fails for $\epsilon<\tfrac12$; for
$\theta=\tfrac12$ the designs tie and loyalty holds. Care against $\mathcal{D}_\emptyset$
behaves the same way: $\Ex[\Harm\mid\Do(\mathcal{D}_0)]=\tfrac12$ and
$\Ex[\Harm\mid\Do(\mathcal{D}_\emptyset)]=\theta$, so care fails for $\theta=0$ and holds for
$\theta=\tfrac12$. The two models differ only on the gap, so both properties are
sensitive to $C$. \qed

\end{document}